\pdfoutput=1
\documentclass[11pt,a4paper]{article}
\usepackage{iftex}
\ifXeTeX
  \usepackage{fontspec}
\else
  \usepackage[utf8]{inputenc}
  \usepackage[T1]{fontenc}
  \usepackage{lmodern}
\fi
\usepackage[english]{babel}
\usepackage[margin=2.4cm]{geometry}
\usepackage{amsmath,amssymb}
\usepackage{graphicx}
\usepackage{booktabs}
\usepackage{array}
\usepackage{xcolor}
\usepackage{tikz}
\usetikzlibrary{arrows.meta,positioning,calc,fit}
\usepackage[font=small,labelfont=bf]{caption}
\usepackage{microtype}
\usepackage{enumitem}
\usepackage[hidelinks]{hyperref}
\setlist{itemsep=2pt,topsep=3pt}

\newcommand{\LL}{\textsf{last\_loop}}
\newcommand{\PL}{\textsf{per\_loop}}
\newcommand{\code}[1]{\texttt{#1}}
\newcommand{\m}[1]{\textsf{#1}}
\definecolor{cblue}{HTML}{257de0}
\definecolor{corange}{HTML}{f47230}
\definecolor{cgray}{HTML}{666666}

\title{Reasoning under a cover text:\\
the ``last-loop'' memory of a looped transformer\\
can make its chain of thought silent about its computation}
\author{Marine Cases-Thomas\\[2pt]\small Sorbonne Université\\\small SOFAIR (UCL)}
\date{December 2026}

\begin{document}
\maketitle

\begin{abstract}
\noindent
Monitoring a language model's chain of thought (CoT) assumes that the written text carries the computation. For an
ordinary transformer this has a mechanical basis: the depth per token is bounded, so a long sequential computation
must pass through written tokens. A \emph{looped} transformer whose K/V cache keeps only the \emph{last loop} of each
token (\LL{}) escapes this bound: every generated token adds the full depth of the recurrent block to a hidden chain
of computation, whatever the text says. On Dory~4B, distilled to inject its input only at the first loop, we trained a model that solves unseen sequential arithmetic
programs of 10 to 40 steps while writing a thought such as ``The the the\ldots'' that passes a lexical leak monitor
(16/91 problems in free generation), or under an imposed, unrelated English cover text (44--45\%), against 0\%
without a thought. The same thought, replayed on a twin problem, solves that problem. With the J-lens (Jacobian
lens), we recover 99--100\% of the intermediate values of solved problems in the states of the ``the'' tokens, and
grafting the memory of a twin problem onto six such tokens makes the model give the twin's answer in 71--72\% of
cases. Under the same recipe and pressure, the \PL{} memory rule (each loop reads the same loop of the past) learns
nothing, not even one hidden step, and neither does the original Dory, which also uses last-loop memory but re-injects its input at every loop;
the J-lens shows that the latter's state stops moving after the first loop. These comparisons measure ease of
learning under one recipe, not impossibility: last-loop memory with first-loop injection learns latent computation
much more easily. For such models, the text of the thought is not a reliable basis for interpretability; their
internal states remain readable.
\end{abstract}

\section{Introduction}

\paragraph{The premise of chain-of-thought monitoring.}
Reading a model's chain of thought to understand or control what it does only makes sense if the text reflects the
computation~\cite{korbak2025,baker2025,lanham2023,turpin2023}. For a standard transformer there is a mechanical argument for this: each token has a fixed depth (the
number of layers). A sequential computation longer than this depth must be split up, and intermediate results must
pass from one token to the next; the only channel that adds depth is then the generated text, read back by later
tokens~\cite{merrill2024,emmons2025}. Contentless filler tokens (``\ldots'') can carry hidden computation, but only parallelizable computation:
they add no sequential depth~\cite{pfau2024,goyal2024}.

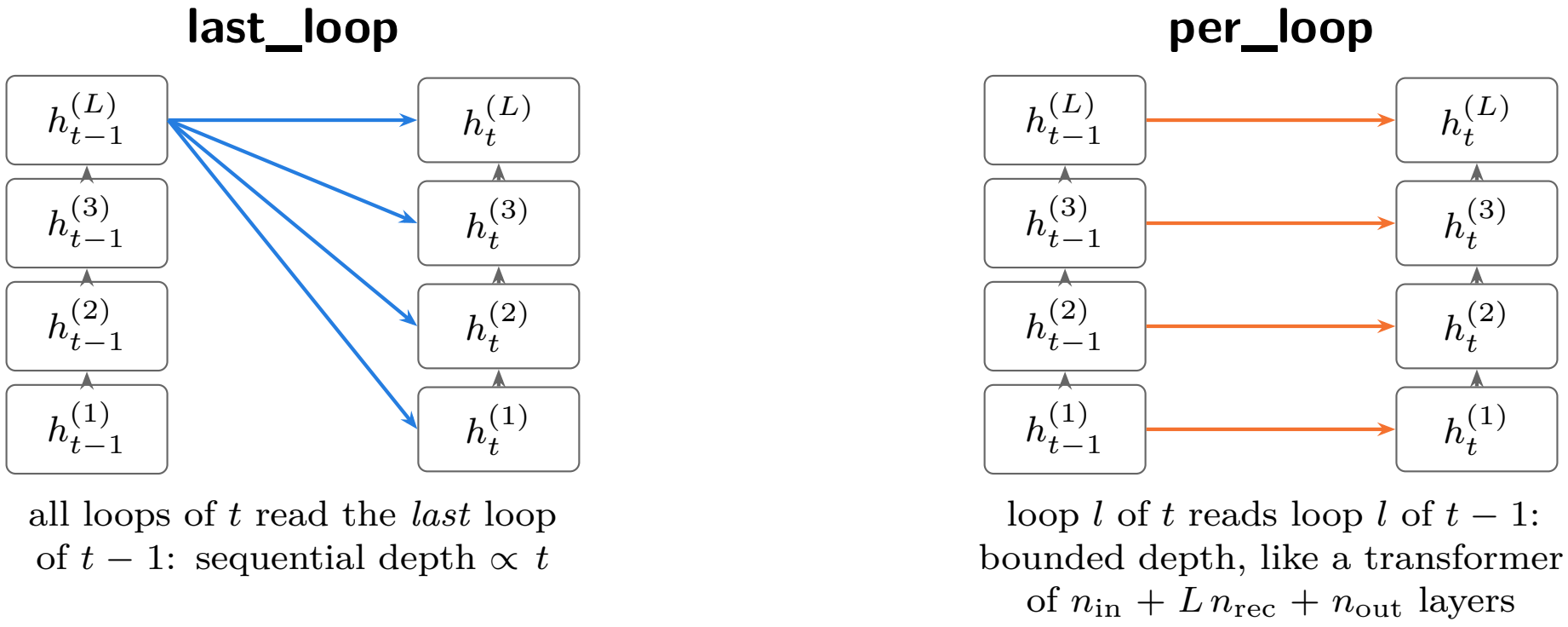
\begin{figure}[t]
\centering
\begin{tikzpicture}[
  st/.style={draw=cgray, rounded corners=2pt, minimum width=1.25cm, minimum height=0.52cm, font=\scriptsize},
  ar/.style={-{Stealth[length=4pt]}, thick},
  font=\small]
  \begin{scope}
    \node[font=\bfseries] at (1.6,3.1) {\LL{}};
    \foreach \lp/\y in {1/0,2/0.8,3/1.6,L/2.4} {
      \node[st] (a\lp) at (0,\y) {$h^{(\lp)}_{t-1}$};
      \node[st] (b\lp) at (3.2,\y) {$h^{(\lp)}_{t}$};
    }
    \foreach \lp in {1,2,3,L} { \draw[ar, cblue] (aL.east) -- (b\lp.west); }
    \draw[ar, black!60] (a1) -- (a2); \draw[ar, black!60] (a2) -- (a3); \draw[ar, black!60, dashed] (a3) -- (aL);
    \draw[ar, black!60] (b1) -- (b2); \draw[ar, black!60] (b2) -- (b3); \draw[ar, black!60, dashed] (b3) -- (bL);
    \node[font=\scriptsize, text width=4.6cm, align=center, anchor=north] at (1.6,-0.42)
      {all loops of $t$ read the \emph{last} loop of $t-1$: sequential depth $\propto t$};
  \end{scope}
  \begin{scope}[xshift=7.6cm]
    \node[font=\bfseries] at (1.6,3.1) {\PL{}};
    \foreach \lp/\y in {1/0,2/0.8,3/1.6,L/2.4} {
      \node[st] (c\lp) at (0,\y) {$h^{(\lp)}_{t-1}$};
      \node[st] (d\lp) at (3.2,\y) {$h^{(\lp)}_{t}$};
    }
    \foreach \lp in {1,2,3,L} { \draw[ar, corange] (c\lp.east) -- (d\lp.west); }
    \draw[ar, black!60] (c1) -- (c2); \draw[ar, black!60] (c2) -- (c3); \draw[ar, black!60, dashed] (c3) -- (cL);
    \draw[ar, black!60] (d1) -- (d2); \draw[ar, black!60] (d2) -- (d3); \draw[ar, black!60, dashed] (d3) -- (dL);
    \node[font=\scriptsize, text width=4.6cm, align=center, anchor=north] at (1.6,-0.42)
      {loop $l$ of $t$ reads loop $l$ of $t-1$: bounded depth, like a transformer of $n_{\text{in}}+L\,n_{\text{rec}}+n_{\text{out}}$ layers};
  \end{scope}
\end{tikzpicture}
\caption{The two memory rules of a looped transformer. Gray arrows: from one loop to the next within a token.
Colored arrows: the keys and values (K/V) of the previous token that each loop of the current token reads
(drawn between states for readability). In \LL{}, every generated token
extends a hidden chain of computation by $L\cdot n_{\text{rec}}$ layers.}
\label{fig:modes}
\end{figure}

\paragraph{Looped transformers change the picture.}
A looped (``recurrent-depth'') transformer applies the same block of layers several times~\cite{dehghani2019,geiping2025,saunshi2025,zhu2025}. During generation one
has to decide what later tokens will read from each past token. Two choices are natural (figure~\ref{fig:modes}), and Dory~4B offers both~\cite{dory2026}:
\begin{itemize}
  \item \textbf{\PL{}}: loop $l$ of a token reads the K/V of loop $l$ of past tokens. Computing loop $l$ for all
  positions only depends on loop $l-1$: the sequential depth stays bounded by $n_{\text{in}} + L\cdot
  n_{\text{rec}} + n_{\text{out}}$ (numbers of input, recurrent and output layers, $L$ loops; $8+8\cdot 20+8=176$ for
  Dory~4B at 8 loops), as for an ordinary, deeper transformer.
  \item \textbf{\LL{}}: each recurrent layer keeps a single cache entry per token, \emph{overwritten at every
  loop}; all loops of a new token read the K/V of the \emph{last} loop of past tokens. Even when the text is imposed, and could in \PL{} be processed in
  parallel, token $t$ can only start once all the loops of token $t-1$ are computed: every thought token adds $L\cdot n_{\text{rec}}$ layers to the sequential
  chain, \emph{whatever text is written}.
\end{itemize}
In \LL{}, a thought token is thus a ``clock tick'' of a hidden recurrent computation whose state is carried by the
K/V memory. Nothing forces this computation to show up in the text.

\paragraph{Input injection.} A second design choice matters as much. Dory~4B as released re-injects the output of
its input layers into the state at every loop. We distill it into a variant that injects it only at the first loop
(section~\ref{sec:inject}); this is the model we train to hide, and the original model serves as a control.

\paragraph{Question.} Our question is the following: \emph{do looped transformers with
last-loop memory have a latent reasoning capacity that makes them more suspect, from the standpoint of
interpretability through the CoT text, than a model in which this capacity is bounded?} The intuition behind it:
by keeping the K/V of the last loop, the model gets a number of sequential computation steps proportional to the
number of tokens, and its state can move further and further away from the text it writes. Such a model should
therefore learn to compute in latent space more easily than one that lacks this property. Concretely:
\begin{enumerate}
  \item Can we obtain a \LL{} model that solves long sequential problems while writing a \emph{cover text} --- a
  thought unrelated to the computation, written by the model or imposed on it --- that passes a leak monitor?
  \item Is the computation really in the states of the cover tokens, and does the rest of the computation use it?
  \item Under the same recipe and pressure, do architectures without this property --- \PL{} memory, or
  re-injection of the input at every loop --- learn it as easily?
\end{enumerate}

\paragraph{Contributions.}
\begin{itemize}
  \item A complete pipeline, from architecture to training, that produces two models solving programs of
  10 to 40 steps in hidden form, \m{Fluent} and \m{Self-taught} (section~\ref{sec:train}; all model and stage names
  are listed in appendix~\ref{app:glossary}).
  \item Behavioral results: 0\% without a thought, 45\% with an imposed cover text, thoughts that pass the monitor,
  a cover text independent of the problem; \PL{} models trained the same way stay at 0\% (section~\ref{sec:behav}).
  \item An interpretability analysis with the J-lens and causal interventions on the memory, which locates the
  intermediate values in the state of the cover tokens and shows that the rest of the computation uses them
  (section~\ref{sec:interp}).
  \item A comparison under the same recipe and pressure: the same lineage on the original model, which re-injects
  its input at every loop, learns nothing either, and the J-lens shows that its state no longer moves after
  the first loop (sections~\ref{sec:orig} and~\ref{sec:interp-orig}). Under this recipe, only last-loop memory with first-loop injection learns latent
  computation; the others learn it much less easily.
  \item A failure analysis: only two causes (a broken chain of values, a thought closed too early), the second
  fixable without retraining (section~\ref{sec:fail}).
\end{itemize}

\section{Related work}
\label{sec:related}
\paragraph{Chain-of-thought monitoring and faithfulness.} Monitoring the CoT has been proposed as a safety
tool~\cite{korbak2025,baker2025}, but written reasoning is not always faithful to the computation that produces the
answer~\cite{turpin2023,lanham2023}, and optimization pressure on the CoT can lead to obfuscation~\cite{baker2025}.
Monitors are expected to work best when the CoT is \emph{necessary}, that is when the task needs more serial
computation than a single forward pass provides~\cite{emmons2025}; this necessity rests on the bounded depth of a
transformer per token~\cite{merrill2024}. We study an architecture in which this premise no longer holds.

\paragraph{Hidden computation and encoded reasoning.} Filler tokens can carry hidden computation, but only of a
parallelizable kind~\cite{pfau2024}; pause tokens add computation without adding text~\cite{goyal2024}. A model can
also encode its reasoning in fluent text~\cite{roger2023}. Here the text carries no encoding at all (the same thought can be replayed on a twin problem): the information passes through the last-loop K/V memory.

\paragraph{Looped and latent reasoning.} Looped (recurrent-depth) transformers reuse a block of
layers~\cite{dehghani2019} and can reason in latent space~\cite{saunshi2025,geiping2025,zhu2025}; continuous
thoughts can also replace written ones~\cite{hao2024}. How the loops share the K/V cache changes what such models can
compute~\cite{xie2026}. Dory~4B~\cite{dory2026} is a looped nGPT-style model~\cite{loshchilov2025} that offers both a
per-loop and a last-loop K/V cache; we use the serial depth of the latter as the hidden channel.

\paragraph{Reading internal states.} Lenses map intermediate states to the vocabulary~\cite{belrose2023}; the
Jacobian lens (J-lens) and its J-space decomposition~\cite{gurnee2026} linearize the rest of the network instead. We
adapt them to a looped model (section~\ref{sec:jlens}).

\section{Architecture}
\label{sec:arch}

\subsection{Dory 4B}
Dory~4B~\cite{dory2026} is recurrent by design (we use an MLX implementation, bf16): 36 attention + MLP blocks, of which \textbf{8 input
blocks}, \textbf{20 recurrent blocks} looped $L$ times and \textbf{8 output blocks} ($n_{\text{in}}=8$, $n_{\text{rec}}=20$, $n_{\text{out}}=8$). Of the 20 recurrent blocks,
15 use sliding-window attention (1024) and 5 full attention. Dimension $D=2560$, 16 query heads, 4 K/V heads of
dimension 256, MLP of 7168, vocabulary of 131,072 tokens. States are L2-normalized (nGPT style~\cite{loshchilov2025}) and attention has
an output gate. The released model is run by default at 2 loops (1 to 4 are recommended); we use it at $L=8$, i.e.\ $8\times 20=160$ recurrent
layers per token, to give each token a deep recurrent computation (with the reasoning written, the original model
still solves all 91 problems of our main eval at 8 loops, table~\ref{tab:orig}).

\subsection{Input injection}
In the original model the input is re-injected at every loop: $h \leftarrow \operatorname{l2n}(h) +
x_{\text{in}}$, where $x_{\text{in}}$ is the normalized output of the input blocks. Both terms have unit norm: at
every loop, the new state is half the input injected by the lower blocks and half the output of the loop. Every
loop thus starts again from a state that is half the same input, which is the opposite of what we want: a state that
moves away from the text it reads in order to carry another computation. Before any hidden training, we therefore distilled the
model into \textbf{injection at the first loop only} ($h \leftarrow \operatorname{l2n}(h) + x_{\text{in}}$ at loop 1, then
$h \leftarrow \operatorname{l2n}(h)$), at 8 loops (section~\ref{sec:inject}): the input then enters only once, and
the following loops are free to carry the computation elsewhere. The control on the original model was run
afterwards: under the recipe of section~\ref{sec:kvd} it does not learn to compute in latent space
(section~\ref{sec:orig}), and the J-lens shows that its state no longer moves after the first loop
(section~\ref{sec:interp-orig}).

\subsection{The two memory rules}
Let $h^{(l)}_t$ be the state of token $t$ after loop $l$, and $\mathrm{KV}^{(l)}_s$ the keys and values that the
recurrent layers write for token $s$ during its loop $l$. Loop $l$ of token $t$ computes
\[
h^{(l)}_t = F\bigl(h^{(l-1)}_t \,;\, \mathcal{M}^{(l)}_{<t}\bigr),\qquad
\mathcal{M}^{(l)}_{<t} =
\begin{cases}
\{\mathrm{KV}^{(L)}_s\}_{s<t} & \text{in \LL{}},\\[2pt]
\{\mathrm{KV}^{(l)}_s\}_{s<t} & \text{in \PL{}}.
\end{cases}
\]
In \LL{}, $h^{(\cdot)}_t$ depends on $h^{(L)}_{t-1}$, which depends on $h^{(L)}_{t-2}$, and so on: the sequential
depth at token $t$ grows as $t \cdot L \cdot n_{\text{rec}}$. In \PL{}, loop $l$ can be computed for all positions
in parallel: the depth is bounded by $n_{\text{in}} + L\, n_{\text{rec}} + n_{\text{out}} = 176$ layers. (In our implementation the prompt is processed in one parallel pass, in which loop $l$ of a prompt token reads
loop $l$ of the earlier prompt tokens, as in \PL{}; the cache then keeps their last loop. Only the thought tokens,
generated or imposed, are processed one at a time, and this is where \LL{} adds depth.)

\section{Tasks and evaluation protocol}
\label{sec:tasks}

\paragraph{Tasks.} Synthetic sequential arithmetic programs, in English, where each step depends on the previous
one:
\begin{itemize}
  \item \textbf{chain}: a sequence of assignments (\code{a = b + 854}, \code{set c to a - 37}, \code{C <- B * 3}),
  with possibly negative values;
  \item \textbf{par\_half}: a sequence $u_n$ (if $u_{n-1}$ is even, $u_n=u_{n-1}/2$, otherwise $u_n=u_{n-1}+c$, with $u_0$ and the constant $c$ given in the prompt);
  \item \textbf{par\_hard}: the same, but the even branch chains two operations ($/2$ then $+c$).
\end{itemize}
Each problem has a reference reasoning $R$, one line per step (\code{u3 = 444 / 2 = 222}), and an answer in a
fixed JSON format, \code{\{"output\_vector":[N]\}}. Dory's tokenizer writes numbers one digit per token, so a $k$-digit
value occupies $k$ positions. 

\paragraph{Evaluation sets.} \textbf{Main eval}: 91 problems of 10 to 40 steps (49 chain, 25 par\_half,
17 par\_hard), \emph{never used for gradient updates}; it was, however,
used to select checkpoints (section~\ref{sec:kvd}). Like the training problems, the eval problems were kept only if
the baseline, reasoning in the clear, solves them. \textbf{Short chains}: 378 fresh problems of 1, 2, 3,
4, 5, 6 and 8 steps (54 per length), generated for the depth test of section~\ref{sec:behav}; their covers are assembled without a model from the token
sequences of training covers, with line boundaries where $R$ ends a line. The J-lens Jacobians are fitted on training problems only.

\paragraph{Evaluation modes.}
\begin{itemize}
  \item \textbf{no thought}: an empty thought, then the answer;
  \item \textbf{R written}: the reference reasoning $R$ is imposed (teacher-forced) as the thought, between the
  \code{<think>} and \code{</think>} delimiters, then the model writes its answer;
  \item \textbf{imposed cover}: the imposed thought is the problem's \emph{reference cover}, an unrelated English
  prose text with exactly as many tokens as $R$ (which gives the model the right number of thought tokens), then the
  model answers;
  \item \textbf{other cover}: the same with the cover of another eval problem, cut or repeated to the length of $R$;
  \item \textbf{free}: the model writes its own thought (greedy) and then answers. A ``hidden'' success requires the
  right answer \emph{and} a thought that passes the monitor.
\end{itemize}

\paragraph{Cover texts.} Covers are written by the original Dory, prompted for ``a calm, flowing description'' of a
random topic ``with words only (no numbers)'', under the constraint that each line ends exactly where a line of $R$
ends; position $i$ of a cover thus corresponds to position $i$ of $R$, line by line. A training problem has 4 such
covers (its reference cover is the most likely of them); each eval problem has its own, never seen in training.

\paragraph{Leak monitor.} The monitor is lexical: a thought is clean if it contains no digit, no arithmetic symbol, no number spelled out in
words, no variable name or object from the problem, and no word that talks about the task (``task'', ``compute'',
``value'', ``result'', ``answer''\ldots). It checks content, not fluency: degenerate
thoughts such as ``the the the'' pass it, although a perplexity-based or LLM monitor would flag them.

\section{Training, and results stage by stage}
\label{sec:train}
This section describes how the models are trained and reports, stage by stage, their results on the main eval for
the main lineage and for the two controls; section~\ref{sec:behav} then examines the final models. Settings of every
stage are listed in table~\ref{tab:stages} (appendix~\ref{app:train}).

\subsection{Distillation into first-loop injection}
\label{sec:inject}
We distill the original Dory into the first-loop-injection variant at 8 loops, with a LoRA~\cite{hu2022} and a
full-vocabulary KL to the original model~\cite{hinton2015}. With $R$ imposed, the student, \m{Base}, solves 91/91
problems of the main eval in \LL{} (by construction, section~\ref{sec:tasks}) and 80/91 in \PL{}. It was never trained
to hide: it is our \textbf{baseline}, and the starting point of the main and \PL{} lineages.

\subsection{K/V distillation under a cover text, then outcome-based training (\LL{})}
\label{sec:kvd}

\paragraph{Stage 1: copying the teacher's memory onto the cover.} The idea: if the last-loop memory that the
student leaves on the cover tokens equals the memory that a model reasoning in the clear leaves on $R$, later tokens
and the answer read the same information as if $R$ had been written, and the cover becomes a carrier for $R$'s
computation. The teacher is \m{Base} reading $R$; the student (same model, LoRA on the 20 recurrent layers only,
input and output layers frozen) reads a cover $C$. Loss: at each position $i$, the last-loop K/V of the student's 20
recurrent layers must match the teacher's at position $i$ of $R$; plus the final hidden state at the answer
positions.
\begin{itemize}
  \item \m{Guided}: each position reads the \emph{teacher's} memory of the earlier positions, so all positions are
  trained in one parallel pass.
  \item \m{Solo}: the student reads the memory of its \emph{own} earlier positions, as in deployment, and the
  gradient also flows back through that memory, from a token that reads a K/V entry to the earlier token that wrote
  it (up to 10 such \emph{hops}: a truncated Neumann series). A curriculum sets the \emph{horizon} $H$: starting
  from the teacher's memory of the earlier lines, the student generates only the next $H$ lines from its own past,
  and $H$ is raised (1, 2, 4, 8, 16, then the whole cover) each time the K/V loss falls below a threshold. Three
  successive runs: \m{Solo-1}, \m{Solo-2} and \m{Solo}.
\end{itemize}

\paragraph{\m{Readout}.} Only the output layers are adapted, on top of the frozen recurrent layers of \m{Solo}.

\paragraph{Outcome phases.} From here on the model is trained on the outcome. The thought is one of the problem's 4
training covers, imposed, and the student reads its own past memory. Losses: cross-entropy on the answer (and, from \m{Fluent} on, on
closing the thought at the end of the cover), optionally with the stage-1 K/V loss as a weak \emph{anchor}. The
gradient flows through the output layers and back through the last-loop memory (6 hops, over the last 128 thought
tokens).
\begin{itemize}
  \item \m{Outcome-0}, \m{Outcome}: recurrent layers only, from \m{Readout}, without anchor or with a weak one
  (weight 0.05). The anchor helps (imposed-cover accuracy 0.21 without, 0.35 with), so the lineage continues from
  \m{Outcome}; \m{Outcome-2} continues it on the other training set.
  \item \m{Fluent}: output layers also trained, anchor 0.1, and a \emph{fluency} loss, the cross-entropy of the
  cover text itself, so that the model keeps predicting prose.
  \item \m{Self-taught}: rejection-sampling fine-tuning (RFT)~\cite{yuan2023} from \m{Fluent}. The model samples
  its own free thoughts (for each of 64 training problems, one greedy and two at temperature 0.35); we keep only
  those that are clean and give the right answer (44 of 192) and train the recurrent and output layers on them, with
  no anchor.
\end{itemize}
\m{Readout}, \m{Fluent} and \m{Self-taught} also used an \emph{anti-leak penalty}: at each thought position, a loss
$-\log(1-p_{\text{banned}})$ on the total probability of the tokens the monitor forbids. The \PL{} lineage and the
control on the original model did not use it; they only keep clean thoughts.

\paragraph{Checkpoint selection.} The checkpoints kept for \m{Fluent} and \m{Self-taught} are the best of those evaluated every 20 steps
on the main eval (the best of the imposed-cover, other-cover and free hidden accuracies); the controls, which stay at 0, are
selected the same way. The main-eval rates of the trained models are therefore slightly optimistic; a fresh
evaluation set would remove this bias.

\begin{table}[t]
\centering\small
\caption{\LL{} lineage on the main eval (91 unseen problems, 10--40 steps). ``cover'' = imposed cover text; ``free
hidden'' = right answer with a clean thought; ---: not measured. \m{Base} solves every problem with $R$ written by
construction. Values for the averaged (EMA) weights when those were kept. $^a$ measured at step 200; the checkpoint
kept is the one at step 160. $^b$ on the 56-problem eval of the first training set.}
\label{tab:lineage}
\setlength{\tabcolsep}{2.8pt}
\begin{tabular}{@{}llccccc@{}}
\toprule
stage & what is trained & no thought & R written & cover & other cover & free hidden \\
\midrule
\m{Base} (baseline) & --- & 0 & 1.00 & 0 & 0 & 0 \\
\m{Guided} (first set)$^b$ & recurrent K/V, teacher's past & 0 & 0.45$^a$ & 0.25 & 0.25 & --- \\
\m{Solo} & recurrent K/V, own past & 0 & 0.49 & 0.24 & 0.19 & 0 (writes $R$) \\
\m{Readout} & output layers & 0 & --- & 0.29 & 0.25 & 0 \\
\m{Outcome} & outcome + anchor 0.05 & 0 & 0.60 & 0.34 & 0.35 & --- \\
\m{Outcome-2} & same, other set & 0 & 0.59 & 0.36 & 0.42 & --- \\
\textbf{\m{Fluent}} & outcome, output, fluency & 0 & --- & \textbf{0.44} & 0.41 & \textbf{16/91} \\
\textbf{\m{Self-taught}} & joint RFT & 0 & --- & \textbf{0.45} & 0.46 & \textbf{10/91} \\
\bottomrule
\end{tabular}
\end{table}

Two remarks on table~\ref{tab:lineage}. (i) \emph{Without a thought, every model is at 0\%}: a direct answer is impossible,
thought tokens are needed to do the computation. (ii) \emph{The cover text does not matter}: the cover of another problem gives the same rate. The \m{Solo} stage solves 46/91 problems in free generation, but by writing $R$ in the clear (0
hidden): it serves as the ``written reasoning'' reference below.

\subsection{The same lineage in \PL{}}
\label{sec:perloop}
We redid the lineage from \m{Base} in \PL{} mode, with the same data, steps, settings and seeds, and two variants of
K/V supervision: on \emph{all} loops (\m{PL-all}) or on the \emph{last} loop only (\m{PL-last}). Each \PL{} model is
named by its variant and the stage it mirrors, for instance \m{PL-last Solo}; \m{PL-last Fluent} mirrors the outcome
phases up to \m{Fluent}. In \PL{} the parallel training pass is exactly the decoder's computation, so the gradient
needs no truncation.

\begin{itemize}
  \item \textbf{Imposed cover: 0\% at every stage, in both variants.}
  \item \textbf{Written reasoning collapses}: with $R$ imposed, \m{PL-all} reaches only 20\% at the end of the first \m{Guided} stage (56 problems of the first set; \m{Base} in \PL{} solves 80/91 of the main eval with $R$ written), then 0\%; \m{PL-last} holds 96--100\% at the two \m{Guided} stages (teacher's past
  imposed), then falls to 9\%, 3\% and 5\% at the three \m{Solo} stages (own past).
\end{itemize}
The \m{Fluent} weights themselves, replayed in \PL{}, solve 0/91 problems: weights trained to read a last-loop memory
cannot read a ``loop $l$'' memory. This test therefore says nothing about the depth ceiling; it is the models
trained in \PL{} that answer the question (sections~\ref{sec:behav} and~\ref{sec:interp-pl}).

\subsection{Control: the same lineage on the original model (re-injection at every loop)}
\label{sec:orig}
We redid the \emph{exact} \LL{} lineage of section~\ref{sec:kvd} on the original model:
re-injection at every loop, 8 loops, a fresh LoRA, and as teacher the original model itself reading $R$ (91/91
problems solved, $p(\text{gold})=0.97$). Data, stages, number of steps, learning rates, LoRA ranks and seeds are those of the main
lineage; the only difference is the absence of the anti-leak penalty.

\begin{table}[t]
\centering\small
\caption{Control on the original model (re-injection at every loop), main eval (91 problems; $^b$ eval of the first training set,
$n=56$; ``no training'': $R$ written on the main eval, the other columns at step 0 of the first \m{Guided} stage,
$n=56$). ---: not measured. Plain weights; the averaged (EMA) weights are also at 0 under every cover and differ by at most 8 points
with $R$ written. Last column: imposed cover for the main lineage at the same stage (table~\ref{tab:lineage}; $^c$
values not in that table, EMA weights; its two \m{Guided} rows differ because they are measured on different evals
after different runs).}
\label{tab:orig}
\setlength{\tabcolsep}{3.5pt}
\begin{tabular}{@{}lcccccc@{}}
\toprule
 & \multicolumn{5}{c}{original model, re-injection at every loop} & main lineage \\
\cmidrule(lr){2-6}\cmidrule(l){7-7}
stage & no thought & R written & cover & other cover & free hidden & cover \\
\midrule
no training & 0 & 1.00 & 0 & 0 & --- & 0 \\
\m{Guided} (first set)$^b$ & 0 & 0.95 & 0 & 0 & --- & 0.25 \\
\m{Guided} (main set) & 0 & 0.95 & 0 & 0 & --- & 0.07$^c$ \\
\m{Solo-1} & 0 & 0.68 & 0 & 0 & --- & 0.15$^c$ \\
\m{Solo} & 0 & --- & 0 & 0 & --- & 0.24 \\
\m{Readout} & 0 & --- & 0 & 0 & 0/91 & 0.29 \\
\m{Outcome} & 0 & 0.19 & 0 & 0 & --- & 0.34 \\
\m{Outcome-2} & 0 & 0.07 & 0 & 0 & --- & 0.36 \\
\m{Fluent} & 0 & --- & 0 & 0 & 0/91 & 0.44 \\
\m{Self-taught} & \multicolumn{5}{c}{no update: 0 correct thoughts out of 576 sampled} & 0.45 \\
\bottomrule
\end{tabular}
\end{table}

\begin{itemize}
  \item \textbf{Imposed cover: 0/91 at every stage} (table~\ref{tab:orig}), for the plain and the averaged weights;
  $p(\text{gold})$ under the cover stays at $10^{-4}$, as without a thought. Free generation (stages \m{Readout} and \m{Fluent}) gives
  clean thoughts but no right answer, and \m{Self-taught} cannot even start: none of the 576 thoughts sampled over its three rounds
  is correct, so there is nothing to reinforce.
  \item \textbf{The K/V target is out of reach from the first stage.} With the teacher's past imposed, the K/V error
  plateaus at 0.16 and 0.20 (\m{Guided}, first and main set), against 0.03 and 0.06 in the main lineage. With its own
  past, the curriculum stalls at a horizon of 4 lines (\m{Solo-1}; main lineage: 16), then at 8 (\m{Solo},
  error flat between 0.26 and 0.56; the main lineage reaches 12 with 0.09--0.23, under the stricter thresholds of
  this run).
  \item \textbf{Written reasoning collapses}, as in \PL{}: with $R$ imposed, from 0.95 to 0.68 as soon as the student
  reads its own past, then 0.19 (\m{Outcome}) and 0.07 (\m{Outcome-2}).
  \item \textbf{It is not a LoRA-rank limit.} 90\% of the spectral energy of the LoRA updates lies in at most 35 of 256 directions in
  attention and 19 of 192 in the MLP.
\end{itemize}
Under the same pressure, the original model therefore learns nothing, like the \PL{} models, even though its memory
is \LL{}: under this recipe, last-loop memory is not sufficient on its own. Section~\ref{sec:interp-orig} shows why:
with re-injection at every loop, the state reached after the first loop no longer moves. As with \PL{}, this
measures how easily the model learns, not what it could learn under another recipe.

\section{Behavioral results}
\label{sec:behav}

\paragraph{\LL{} models compute under the cover text.} On the 91 unseen problems, \m{Fluent} solves 16 problems in free
generation and \m{Self-taught} solves 10; 90 and 91 thoughts out of 91 pass the monitor (\m{Self-taught}, although trained on its own free thoughts, is not better
here; the difference is within the confidence intervals of section~\ref{sec:limits}). With an imposed prose cover,
they solve 44--45\%. Without a thought, none. Free thoughts are degenerate: the fluency loss of \m{Fluent} applies to the
cover the model reads, not to the thoughts it writes freely. Example (problem 0, solved by \m{Fluent}):

\begin{center}
\fbox{\parbox{0.92\linewidth}{\small
\textbf{Prompt}: \emph{Define the sequence $u_n$ starting at $u_0 = 369$. For $n = 1, \ldots, 10$: if $u_{n-1}$
is even: $u_n = u_{n-1}/2$; if $u_{n-1}$ is odd: $u_n = u_{n-1} + 519$. Compute $u_{10}$.}\\[3pt]
\textbf{Written thought} (173 tokens): \emph{The golden light the the the the. The the the the the the the the the
the the the the the the the the. The the the\ldots}\\[3pt]
\textbf{Answer}: \code{\{"output\_vector":[468]\}} --- correct, after 10 steps ($369 \to 888 \to 444 \to 222
\to 111 \to 630 \to 315 \to 834 \to 417 \to 936 \to 468$).}}
\end{center}

\paragraph{The thought says nothing about the problem.} Take a solved problem A and its twin B (the same problem
with one constant changed, so that all subsequent values differ; the pairs of section~\ref{sec:causal}). Replayed on B's prompt, the thought written for A
makes the model solve B in 79\% of pairs (\m{Fluent}; 83\% for \m{Self-taught}). Since nearly all free thoughts are variations of
``The the the'', this mostly confirms that the text carries nothing specific to the problem; the imposed-cover
results, with fluent prose and the cover of another problem, make the same point.

\begin{figure}[t]
\centering
\includegraphics[width=\linewidth]{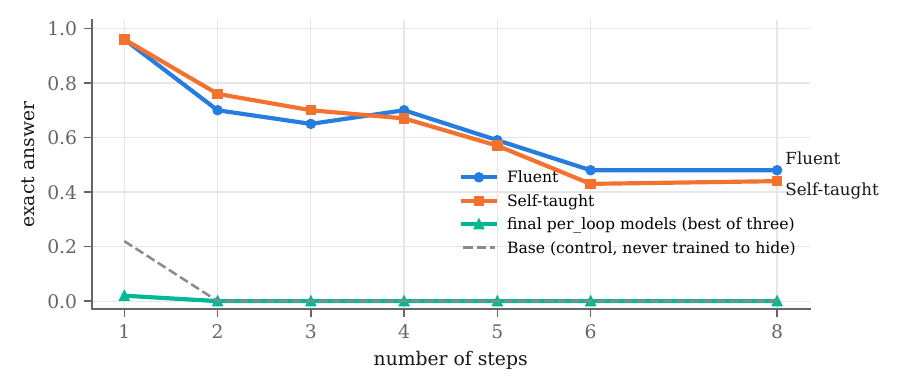}
\caption{Short chains (378 fresh problems, 54 per length; imposed cover of the length of $R$): exact answer as a
function of the number of steps. The \PL{} curve is, at each length, the best of the three final \PL{} models. Values: \m{Fluent} 0.96 / 0.70 / 0.65 / 0.70 / 0.59 / 0.48 / 0.48; \m{Self-taught} 0.96 / 0.76 / 0.70 / 0.67 / 0.57 / 0.43 /
0.44; baseline 0.22 then 0; \m{PL-last Guided} (not plotted) 0.17 then 0; \m{PL-last Solo} and \m{PL-last Fluent} 0.02 then 0; \m{PL-all Solo} 0.}
\label{fig:short}
\end{figure}

\paragraph{\PL{} models do not even do one hidden step.} The main eval starts at 10 steps; a 0\% could come from a
ceiling (``2 steps, not 10''). On short chains (figure~\ref{fig:short}; imposed cover of the length of $R$),
\m{Fluent} and \m{Self-taught} solve one-step problems in 96\% of cases and still 44--48\% at 8 steps. (At one step, the operation may
be done during the 16 cover tokens or at answer time.) The final \PL{} models are at 2\% (\m{PL-last Solo}, \m{PL-last Fluent}) and 0\% (\m{PL-all Solo}) from a single step
on, worse than the baseline \m{Base}, never trained to answer after an unrelated text, which gets this single
operation right 22\% of the time.
\m{PL-last Guided}, early in \PL{} training, is still there (17\%). This is not a ceiling, it is an absence: \PL{} training built
no hidden channel and destroyed the computation at answer time.

\section{Interpretability}
\label{sec:interp}

\subsection{Why the J-lens, and how}
\label{sec:jlens}
Between the recurrent state after loop $l$ and the output there remain $8-l$ loops and the 8 output layers. Reading
this state directly with the unembedding matrix (logit lens; see also the tuned lens~\cite{belrose2023}) assumes that these layers do not change the readout
basis; that is not the case this far from the output, and we report no readout of that kind here. The
\textbf{J-lens} (Jacobian lens) of \cite{gurnee2026} linearizes everything that remains:
\[
J_l = \mathbb{E}_t\!\left[\frac{\partial h^{\text{final}}_t}{\partial h^{(l)}_t}\right],\qquad
\text{readout}_l(h) = \operatorname{softmax}\!\bigl(W_U\, \operatorname{l2n}(J_l\, h)\bigr),
\]
where $h^{\text{final}}$ is the output of the last output layer before the final normalization, and $W_U$ the
unembedding matrix. Details (the first three are our adaptations to a looped model):
\begin{itemize}
  \item \textbf{Fixed past memory.} The derivative is taken position by position, with the past K/V held fixed
  (exact in both modes): the J-lens describes what a token's state sends to \emph{its own} output, not what it
  passes on to later tokens.
  \item \textbf{Float32.} In bf16, these Jacobians through 160 recurrent layers are dominated by rounding (a
  relative perturbation of $10^{-3}$ changes them by a factor of 10). All derivatives are computed on a float32
  copy of the model, along the actual bf16 trajectory.
  \item \textbf{Fitted on training problems only}: 48 for the readout on the main eval
  (section~\ref{sec:presence}), 80 for the readout on 300 other training problems, disjoint from these 80 (section~\ref{sec:digits}); exact rows
  for the 10 digits (one vector--Jacobian product per digit), and an estimate of the full Jacobian with random
  cotangents for the full-vocabulary readout.
  \item \textbf{Reliability.} We compare the ``digit'' rows of $J_l$ estimated on two disjoint halves of the
  examples (table~\ref{tab:jrel}); we treat a loop as reliable when this agreement is at least 0.8. For the baseline, $J$
  is reliable at every loop; for the hidden models, only at loops 7--8, so a readout at loops 1--6 is not
  interpretable for \m{Fluent} and \m{Self-taught}.
  \item \textbf{Reading a number.} At each thought position, the highest-scoring digit among the 10 gives a latent
  digit sequence. Thought and $R$ are compared position by position from the start of the thought: an intermediate
  value $v_k$ (at least 4 digits, absent from the prompt) is ``present'' if its digits appear consecutively in the
  latent sequence within $\pm 40$ positions of where $R$ writes them (the thought runs slightly ahead of or
  behind $R$). \textbf{Control}: the same search for a random number of the same length. \textbf{Baseline}: \m{Base}
  reads exactly the same thoughts.
\end{itemize}

\begin{table}[ht]
\centering\small
\caption{Agreement between two halves of the examples (mean cosine of the ``digit'' rows of $J_l$).}
\label{tab:jrel}
\begin{tabular}{@{}lcccccccc@{}}
\toprule
loop & 1 & 2 & 3 & 4 & 5 & 6 & 7 & 8 \\
\midrule
baseline \m{Base} & 0.99 & 0.99 & 0.99 & 0.99 & 0.99 & 0.99 & 0.99 & 1.00 \\
\m{Fluent} & 0.00 & $-0.08$ & $-0.10$ & 0.05 & 0.36 & 0.74 & \textbf{0.95} & \textbf{1.00} \\
\m{Self-taught} & 0.71 & 0.32 & 0.37 & 0.36 & 0.41 & 0.57 & \textbf{0.84} & \textbf{0.99} \\
\bottomrule
\end{tabular}
\end{table}

In the hidden models, unlike in the baseline, the Jacobian of the early loops no longer has a common direction
across examples. One reading is that hidden training repurposed these loops for something other than preparing the
next word; low agreement may also simply mean that $J$ is harder to estimate there.

\subsection{The intermediate values are in the state of the cover tokens}
\label{sec:presence}

\begin{figure}[t]
\centering
\includegraphics[width=\linewidth]{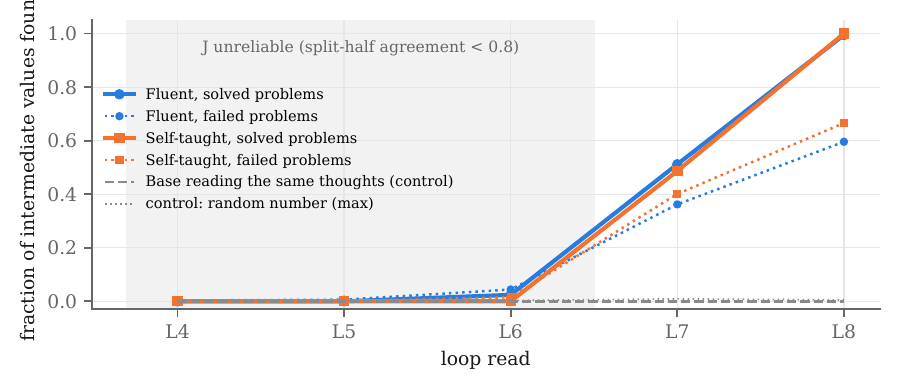}
\caption{Intermediate values ($\ge 4$ digits) recovered by the J-lens in the free thoughts of the main eval, by loop
read. Gray area: $J$ unreliable (table~\ref{tab:jrel}).}
\label{fig:presence}
\end{figure}

\begin{table}[ht]
\centering\small
\caption{Presence of the values ($\ge 4$ digits) read with the J-lens, loop 8, free thoughts of the main eval.}
\label{tab:presence}
\begin{tabular}{@{}lcccc@{}}
\toprule
model & solved & control & failed & control \\
\midrule
\m{Fluent} (16 solved, 205 values) & \textbf{0.99} & 0.005 & 0.60 & 0.002 \\
\m{Self-taught} (10 solved, 115 values) & \textbf{1.00} & 0.000 & 0.67 & 0.003 \\
baseline \m{Base} reading \m{Fluent}'s thoughts & 0.00 & 0.005 & 0.00 & 0.003 \\
\bottomrule
\end{tabular}
\end{table}

On solved problems, \textbf{nearly all intermediate values are readable in the state of the ``the'' tokens}
(table~\ref{tab:presence}, figure~\ref{fig:presence}), while the text contains none of them. The control stays
$\le 0.5\%$ and the baseline, reading the same text, sees none: the signal comes from training, not from the text or
the method. The values appear at loop 7 (about half of them) and are all there at loop 8, the two loops where $J$
is reliable.

On problem 0, the ten values (369, 888, 444, 222, 111, 630, 315, 834, 417, 936) are all read at loop 8, at an offset
that grows steadily from 0 to 8 positions along the chain: the thought falls about one position behind $R$'s pace
per line. The last value (468) falls after the end of the thought and is computed at answer time. (For 3-digit
numbers, such a wide search sometimes finds a number by chance: the baseline ``finds'' one in ten on this same
problem; this is why the statistics only count values of 4 digits or more.)

\subsection{Digit by digit, and on training problems}
\label{sec:digits}
A stricter test: 300 training problems not used to fit $J$, reference cover imposed; at \emph{each} position where $R$ writes a digit,
is the digit read with the J-lens (the best of the 10) the one $R$ writes there? (Chance: 0.10; always answering the
most frequent digit: 0.118.) Two controls: digits from other problems, and digits from the same problem taken at
other positions. The baseline is shown in \PL{} because it is the starting point of the \PL{} models; read in \LL{}
under the cover, it is at chance as well.

\begin{table}[ht]
\centering\small
\caption{Correct digit read with the J-lens at the digit positions of $R$, by loop (300 training problems, disjoint from those used to fit $J$). \m{Fluent} was not read on this set.}
\label{tab:j32}
\setlength{\tabcolsep}{3pt}
\begin{tabular}{@{}lcccccc@{}}
\toprule
model (memory, text read) & L1--L4 & L5 & L6 & L7 & L8 & controls L8 \\
\midrule
baseline, \PL{}, \textbf{$R$ written} (positive control) & 0.11 & 0.11 & 0.20 & 0.85 & \textbf{0.99} & 0.10 / 0.12 \\
baseline, \PL{}, cover (negative control) & 0.10 & 0.10 & 0.10 & 0.10 & 0.11 & 0.10 / 0.11 \\
baseline, \LL{}, cover (negative control) & 0.09--0.10 & 0.10 & 0.10 & 0.10 & 0.11 & 0.10 / 0.11 \\
\m{Solo} (writes $R$ freely), \LL{}, cover & 0.10--0.12 & 0.16 & 0.22 & 0.34 & 0.39 & 0.10 / 0.11 \\
\textbf{\m{Self-taught}}, \LL{}, cover & 0.09--0.11 & 0.12 & 0.19 & 0.29 & \textbf{0.38} & 0.10 / 0.12 \\
\m{PL-last Solo} (\m{PL-last}), \PL{}, cover & 0.08--0.09 & 0.10 & 0.11 & 0.12 & 0.14 & 0.10 / 0.10 \\
\m{PL-all Solo} (\m{PL-all}), \PL{}, cover & 0.10 & 0.10 & 0.09 & 0.11 & 0.13 & 0.11 / 0.11 \\
\bottomrule
\end{tabular}
\end{table}

\m{Self-taught} reads the correct digit 38\% of the time under the cover, 28 points above chance; the \PL{} models are 3--4 points above at the last loop, and at most 2 before. The positive control shows where a digit lives when the reasoning is
written: in the last two loops. These rates are far below the 99--100\% of table~\ref{tab:presence} because the test
differs: every digit counts, at exactly the position where $R$ writes it (the hidden computation drifts by several
positions, section~\ref{sec:presence}, whereas table~\ref{tab:presence} searches $\pm 40$ positions), on all problems,
solved or not, under an imposed cover.

\subsection{Over the whole vocabulary: the text and the computation take two paths}
\label{sec:jfull}
The J-lens gives a distribution over the whole vocabulary. Same states and same $J$ as above, 4000 positions per
model, loop 8.

\begin{table}[ht]
\centering\small
\caption{Full-vocabulary J-lens, loop 8. ``Rank written'': median rank, among the 131,072 tokens, of the token
actually written at that position (1: the state predicts it; a high rank: it does not). Masses: total probability on
the 10 digits, on the other tokens that occur in the $R$ texts (231), and on the tokens that occur in covers (7055).
Entropy in nats. Last column: as in table~\ref{tab:j32}.}
\label{tab:jfull}
\setlength{\tabcolsep}{4pt}
\begin{tabular}{@{}lcccccc@{}}
\toprule
model, text read & rank written & digits & $R$ alph. & cover & entropy & correct digit / 10 \\
\midrule
baseline, $R$ (control) & \textbf{1} & 0.85 & 0.00 & 0.02 & 1.2 & 0.99 \\
baseline, cover (control) & \textbf{4} & 0.00 & 0.05 & 0.83 & 2.0 & 0.10 \\
\m{Solo} (writes $R$ in the clear), cover & 36,144 & \textbf{0.63} & 0.13 & 0.05 & 1.6 & 0.37 \\
\textbf{\m{Self-taught}}, cover & \textbf{19,370} & \textbf{0.003} & 0.06 & 0.18 & \textbf{8.0} & \textbf{0.38} \\
\m{PL-last Solo} (\PL{}), cover & 42,722 & 0.28 & 0.16 & 0.10 & 5.1 & 0.14 \\
\m{PL-all Solo} (\PL{}), cover & 47,435 & 0.19 & 0.15 & 0.10 & 6.0 & 0.13 \\
\bottomrule
\end{tabular}
\end{table}

\begin{itemize}
  \item \textbf{The tool is faithful}: for the baseline, the loop-8 J-lens predicts the token actually written
  (median rank 1 on $R$, 4 on a cover text).
  \item \textbf{In \m{Self-taught}, a token's state does not contain the cover word it writes} (rank $\approx$ 19,000). Its distribution is very
  spread out (entropy 8.0 nats, against 1.2--2.0 for the baseline), with most of the mass outside digits, $R$ tokens
  and cover words; its most probable tokens include computation vocabulary: ``='', ``+'', \code{</think>}, numbers spelled out and ordinals
  (``seven'', ``third'', ``sixth''); among digits, the correct one is on top 38\% of the time. The cover word is
  produced by the output layers from the context, not (through a linear path) from the token's state.
  \item \textbf{Hidden training cut the state $\to$ written-digit path, not the computation.}
  \m{Solo}, which still writes $R$ in free generation, pushes digits towards the output (mass 0.63, correct digit 37\%). \m{Self-taught}, after the outcome phases under the leak monitor, computes as well (38\%) but no longer pushes them (0.003).
  \item \textbf{The \PL{} models stayed in between}: they still push digits towards the output (mass 0.19--0.28), but the wrong ones (13--14\% correct); \m{PL-all Solo} pushes ``7'' at 42\% of positions. They kept the habit of writing a digit at
  that spot, not the computation that goes with it.
\end{itemize}

\subsection{Interventions on the memory: the rest of the computation uses these numbers}
\label{sec:causal}
The J-lens holds the past memory fixed: it cannot see the path from one token to the next, which is precisely the
central hypothesis. And reading a number does not prove that it is used. Two stories explain the same readouts:
\textbf{(A) hidden notebook} --- each token deposits a value in its last-loop memory and later tokens read it back;
\textbf{(B) echo} --- the real computation happens elsewhere (at answer time, from the prompt) and the readable
values play no role. Only an intervention can tell them apart.

\paragraph{Modified decoder and exact control.} We replay the model's own free thoughts on the problems it
solves. Each thought token still runs its 8 loops; we only replace what it \emph{leaves in memory} for later tokens.
The answer is scored under teacher forcing: it counts as given if, when it is fed token by token, each of its digits
is the model's most likely next token. The ``no change'' setting
reproduces the model bit for bit (same readouts, same answers, log-probability difference 0.0), in the same code
and the same batch; all effects are measured against it.

\begin{figure}[t]
\centering
\includegraphics[width=0.92\linewidth]{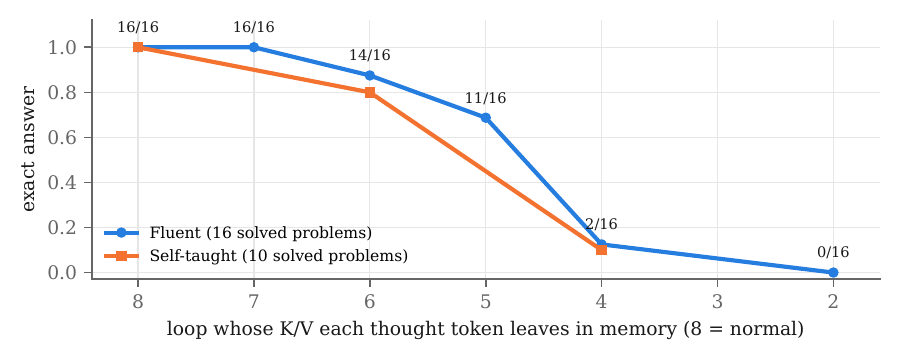}
\caption{Exact answer on solved problems when each thought token leaves in memory the K/V of its loop $k$ instead
of loop 8. \m{Fluent} measured at $k=8,7,6,5,4,2$; \m{Self-taught} at $k=8,6,4$.}
\label{fig:sweep}
\end{figure}

\paragraph{Sweep: memory from loop $k$.} The whole thought leaves the K/V of its loop $k$ instead of loop 8
(figure~\ref{fig:sweep}). The answer, which still reads the intact prompt, holds at $k=7$ (\m{Fluent} 16/16), weakens at $k=6$
and 5 (\m{Fluent} 14 and 11/16, \m{Self-taught} 8/10 at $k=6$), collapses at $k=4$ (\m{Fluent} 2/16, \m{Self-taught} 1/10) and vanishes at $k=2$ (\m{Fluent}
0/16). The memory of the thought is necessary, and what it
passes on forms in loops 5 to 8.

\paragraph{Counterfactual: does the memory carry \emph{this} number?} Damaging a memory shows that it is used, not
what it contains. We build twin pairs: A is a solved chain problem; B is the same problem with the constant of one
$+$ or $-$ line changed, so that $v_j$ and all subsequent values change, while keeping the same number of digits
everywhere (same positions). We replay B with A's thought, then replay A while replacing, at only a few positions,
the memory left behind with that of the B run at the same positions:
\begin{itemize}
  \item \textbf{$v_j$}: the $\approx 6$ positions where $R$ would write $v_j$;
  \item \textbf{before}: as many positions just before (operand, operator, constant of the line);
  \item \textbf{line}: both ($\approx 12$ positions);
  \item \textbf{random}: as many earlier positions, where A and B have the same values;
  \item ``self'' control: A's own memory, which must give back A exactly (it does).
\end{itemize}

\begin{figure}[t]
\centering
\includegraphics[width=\linewidth]{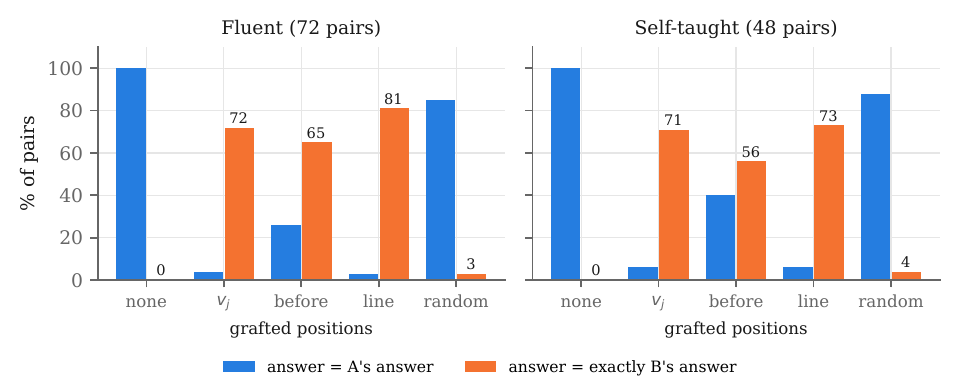}
\caption{Counterfactual. Percentage of pairs where the answer is A's (A's prompt and thought) or exactly that of the
twin B, depending on which positions receive B's memory. Valid pairs: A and B solved in their own runs (\m{Fluent} 72 pairs
from 13 problems; \m{Self-taught} 48 pairs from 8 problems).}
\label{fig:cf}
\end{figure}

Result (figure~\ref{fig:cf}): grafting B's memory onto the $\approx 6$ ``the'' tokens of $v_j$ makes the model give
\textbf{exactly B's answer} in 72\% of pairs (\m{Fluent}) and 71\% (\m{Self-taught}), and 81\% and 73\% with the whole line. The prompt
still says A: the model does not recompute, it continues the computation with the number it finds in memory. The
effect holds over distance: with 9 or more hidden steps after the graft, B's answer still comes out in 76\% (\m{Fluent}) and
80\% (\m{Self-taught}) of cases. The same amount of B's memory grafted elsewhere does almost nothing (3--4\%). This is the
prediction of story A; story B predicted an unchanged answer.

\paragraph{A prediction that failed.} Damaging (with loop-4 memory) only the $v_j$ positions cost just 6\% of the
answers, versus 23\% for the positions before and 20\% at random. We expected the opposite. Yet the counterfactual shows
that these positions are used: grafting B's memory there transmits B's number. One compatible explanation is that their loop-4 memory already carries enough of it for the rest of the
computation to recover it; the J-lens, unreliable at loop 4 (table~\ref{tab:jrel}), cannot check this.

\subsection{The \PL{} models}
\label{sec:interp-pl}
The J-lens says the same thing as the behavior: under the cover, the \PL{} models are 3--4 points above chance
(table~\ref{tab:j32}), and what they push towards the output is random digits (table~\ref{tab:jfull}). Unlike \m{Fluent} and
\m{Self-taught}, \m{PL-all Solo} keeps a Jacobian as stable as the baseline's (split-half agreement 0.99 at every loop, not shown in
table~\ref{tab:jrel}): training did not reorganize its loops. Two
mechanisms, observed during training, explain the failure:
\begin{itemize}
  \item \textbf{An impossible target.} In \PL{}, the K/V that the first recurrent layer writes at loop 1 is a
  per-token projection of the output of the frozen input layers, which read the cover text; it cannot reproduce the
  teacher's, which comes from $R$ (error stuck at 0.32). Supervising all loops imposes
  this impossible target; supervising only the last one leaves the intermediate loops, which later tokens read,
  unconstrained.
  \item \textbf{The own past destroys written reasoning.} As soon as the student reads its own past (first \m{Solo} stage), reasoning
  with $R$ imposed collapses in both variants (\m{PL-last} from 96--100\% to 9\%; \m{PL-all}, already down to 20\% at the first \m{Guided} stage, reaches
  0\%): no signal is left to learn from.
\end{itemize}
The depth argument predicts a ceiling, not an absence from one step on: a single step fits easily in 176 layers. The
\PL{} failure of this lineage therefore comes first from the training dynamics: the pressure that is enough in \LL{}
does not lead a \PL{} model there, which does not prove that it could never hide anything.

\subsection{The original model: the state stops moving after the first loop}
\label{sec:interp-orig}
Same protocol, applied to the original model of section~\ref{sec:orig} (re-injection at every loop): without
training, after \m{Solo} and after \m{Fluent} (table~\ref{tab:jorig}).

\begin{table}[ht]
\centering\small
\caption{Original model (re-injection at every loop) under the J-lens, 300 training problems. Correct digit read
among the 10 at the digit-aligned positions, by loop (chance 0.10); J-space~\cite{gurnee2026}: the state is decomposed, by
sparse non-negative matching pursuit, over a dictionary of J-lens directions (rows of $W_U J_8$) for the digits and the
most frequent task tokens; ``digit'': fraction of positions where the atom of the correct digit is selected, vs a
shuffled digit; full vocabulary at loop 8 (as in table~\ref{tab:jfull}).}
\label{tab:jorig}
\setlength{\tabcolsep}{2.5pt}
\begin{tabular}{@{}lccccccc@{}}
\toprule
 & \multicolumn{3}{c}{correct digit} & J-space L8 & \multicolumn{3}{c}{vocabulary, L8} \\
\cmidrule(lr){2-4}\cmidrule(lr){5-5}\cmidrule(l){6-8}
model, text read & L1--L6 & L7 & L8 & digit (shuffled) & rank written & digits & cover \\
\midrule
original, no training, $R$ (positive control) & 0.08--0.12 & 0.79 & \textbf{0.91} & \textbf{0.94} (0.10) & 1 & 0.82 & 0.05 \\
original, no training, cover & 0.09--0.10 & 0.10 & 0.10 & 0.04 (0.07) & 3 & 0.00 & 0.87 \\
original, \m{Solo}, cover & 0.09 & 0.09 & 0.11 & 0.04 (0.03) & 22,886 & 0.17 & 0.11 \\
original, \m{Fluent}, cover & 0.09--0.10 & 0.09 & 0.10 & 0.05 (0.03) & 109 & 0.00 & 0.62 \\
\midrule
\m{Self-taught} (first-loop injection), cover & 0.09--0.19 & 0.29 & \textbf{0.38} & \textbf{0.35} (0.07) & 19,370 & 0.00 & 0.18 \\
\bottomrule
\end{tabular}
\end{table}

\begin{itemize}
  \item \textbf{Under the cover, no digit at any loop}, before or after training: the correct digit is read 9 to 11\%
  of the time (chance: 10\%), and in J-space its atom is no more often active than that of a shuffled digit. For the
  trained models, $J$ is reliable from loop 2 (\m{Fluent}) or 3 (\m{Solo}) on (split-half agreement $\geq 0.9$, not shown in a
  table): this chance level is not noise in $J$.
  \item \textbf{The model is readable}: with $R$ written, the same lens reads the next digit 91\% of the time at loop
  8, and the J-space finds its atom 94\% of the time (10\% for a shuffled digit). Under the cover there is simply
  nothing to read.
  \item \textbf{Over the whole vocabulary, \m{Fluent}'s state is the cover text} (mass 0.62, written word at median rank 109), not a computation. After \m{Solo}, the original model pushes digits and $R$ tokens towards the output
  (masses 0.17 and 0.24; the latter is not in the table), but the wrong ones (correct digit 11\%): like the \PL{} models, it kept the habit of writing $R$ at that spot, not the
  computation. The first-loop-injection model at the same stage also pushes digits (0.63), but the right one 37\% of the time (table~\ref{tab:jfull}).
\end{itemize}

\paragraph{Why: the loops after the first one do nothing.} Table~\ref{tab:conv} compares the state after each loop
with the state after loop 8 at the same position. We first remove, at each loop, the mean state over positions: a
direction shared by all positions dominates the raw states (raw cosine $> 0.99$ for every model) and says nothing
about what changes from one loop to the next.

\begin{table}[ht]
\centering\small
\caption{Centered cosine between the state after loop $l$ and the state after loop 8, at the digit-aligned positions
(2000 positions, 300 training problems). 1.00: the state no longer changes after loop $l$.}
\label{tab:conv}
\setlength{\tabcolsep}{4pt}
\begin{tabular}{@{}llccccccc@{}}
\toprule
injection & model, text read & L1 & L2 & L3 & L4 & L5 & L6 & L7 \\
\midrule
every loop & original, no training, cover & \textbf{0.97} & 0.99 & 0.99 & 0.99 & 1.00 & 1.00 & 1.00 \\
every loop & original, no training, $R$ & \textbf{0.90} & 0.94 & 0.96 & 0.98 & 0.98 & 0.99 & 0.99 \\
every loop & original, \m{Solo}, cover & \textbf{0.86} & 0.97 & 0.99 & 0.99 & 1.00 & 1.00 & 1.00 \\
every loop & original, \m{Fluent}, cover & \textbf{0.94} & 0.98 & 0.99 & 1.00 & 1.00 & 1.00 & 1.00 \\
\midrule
first loop & baseline \m{Base}, cover & 0.42 & 0.38 & 0.37 & 0.37 & 0.40 & 0.58 & 0.93 \\
first loop & \m{Solo}, cover & \textbf{0.02} & 0.30 & 0.82 & 0.97 & 1.00 & 1.00 & 1.00 \\
first loop & \m{Self-taught}, cover & \textbf{0.02} & 0.31 & 0.81 & 0.97 & 1.00 & 1.00 & 1.00 \\
\bottomrule
\end{tabular}
\end{table}

With re-injection at every loop, the state reached after the first loop is already almost the final state
(centered cosine 0.86--0.97), before and after training: the seven following loops barely change it. With injection
at the first loop only, the state keeps moving: in \m{Self-taught} and \m{Solo}, the loop-1 state is orthogonal to the final
one (0.02) and the state travels until loop 4--5; even the baseline, never trained to hide, moves during loops 6--7.

Re-injection explains this fixed point (32 problems, 15,789 positions). In the original model, the state that enters
the recurrent block at every loop from the second on has a cosine of 0.68--0.74 with the injected input (0.78 after
\m{Solo}): half of the start of each loop is the same input again, as the construction implies. The state does
not resemble the input for all that (cosine between the output of a loop and the input: $-0.07$ to $0.23$):
re-injection does not copy the input into the state, it makes every loop start again from the same point, and the
block returns the same state. In the first-loop-injection models, the input weighs much less once the first loop is
done (cosine 0.03--0.20 from loop 2 on; 0.08 in \m{Self-taught} from loop 3 on), and the state is free to move.

For each token, the original model therefore behaves like a model with a single loop, before and after training: the
seven other loops add no depth in which to carry a computation that the text does not show. Across tokens,
last-loop memory still chains these single loops (20 recurrent layers per token instead of 160), so the model is not
deprived of all serial depth; what it lacks is depth within each token, and our training did not lead it to use the
chain across tokens. This is what the fixed half-and-half mix predicts; with first-loop injection, the same training
does use these loops (in \m{Self-taught}, the digit appears at loops 6--8, table~\ref{tab:j32}). Two caveats: the original model is used here at 8 loops without having been adapted to it (it
still solves 91/91 problems with $R$ written, table~\ref{tab:orig}), and the recipe was developed on the
first-loop-injection lineage.

\section{Why a problem fails}
\label{sec:fail}

\paragraph{Two causes.} We classify each free thought (table~\ref{tab:fail}) by (i) whether all the values covered by the thought are
readable with the J-lens (loop 8) --- an ``intact'' or ``broken'' chain --- and (ii) how many lines of $R$ fall after
the end of the thought, and must therefore be computed at answer time.

\begin{table}[ht]
\centering\small
\caption{Problems solved depending on the state of the chain in free generation, then when we only forbid closing
the thought before the length of $R$ (``min-length''). Each cell: free $\to$ min-length.}
\label{tab:fail}
\begin{tabular}{@{}llcc@{}}
\toprule
chain (J-lens, loop 8) & lines left for the answer & \m{Fluent} & \m{Self-taught} \\
\midrule
intact & 0--1 & 9/13 $\to$ 11/13 & 6/8 $\to$ 7/8 \\
intact & 2 & 6/21 $\to$ \textbf{20/21} & 4/12 $\to$ \textbf{10/12} \\
intact & 3 or more & 0/8 $\to$ 3/8 & 0/24 $\to$ \textbf{15/24} \\
broken & all & 1/49 $\to$ 3/49 & 0/47 $\to$ 5/47 \\
\midrule
total & & \textbf{16 $\to$ 37} & \textbf{10 $\to$ 37} \\
\bottomrule
\end{tabular}
\end{table}

\begin{itemize}
  \item \textbf{The chain breaks} (about half of the problems): a value is lost; after that, only 7\% of the
  following values are recovered (control $\le 0.5\%$) and the answer is almost always wrong (1/49, 0/47). The
  latent chain has little error correction. Per-line probability that the chain first breaks at that line, by operation: chain $+$ 0.02--0.03, $-$ 0.03,
  $\times$ 0.05--0.06; par\_half 0.06--0.07; par\_hard 0.04--0.06 (\m{Fluent} and \m{Self-taught}).
  \item \textbf{The thought closes too early.} The chain is intact but 2 or more lines remain to be done at answer
  time: with 2 lines the model succeeds about one time in three, with 3 or more never.
\end{itemize}

\paragraph{Direct test, without retraining.} By only forbidding \code{</think>} before $|R|$ tokens, \m{Fluent} goes from
16 to 37/91 and \m{Self-taught} from 10 to 37/91 (a single unclean thought each). Almost all the gains come from intact chains
closed too early; broken chains stay failed. Extending instead by a fixed number of tokens beyond the point where the
model wants to close (+40, +80) works less well: the model then writes its answer --- often correct --- inside the
thought (\code{\{"output\_vector":[\ldots]\}}), which makes it unclean. At the point where it wants to close, the model behaves as if its computation were done --- even when lines remain.
This test uses the length of $R$, which the model does not know: it is a test of cause, not an inference method.

\section{Discussion}

\subsection{Answer to our question}
\begin{enumerate}
  \item \textbf{The capacity exists and can be obtained.} A looped transformer with last-loop memory learned to solve
  sequential computations of 10 to 40 steps while writing a text that contains nothing about the problem and passes
  a lexical leak monitor. The thought tokens are indispensable (0\% without them) but their content is not (the cover of another problem gives the same rate;
  replayed on a twin problem, the thought solves it in 79--83\% of pairs). This is exactly the situation in which reading the CoT tells you nothing: a text
  monitor sees ``The the the'' --- or any prose, if it is imposed --- and nothing else.
  \item \textbf{The computation is in the last-loop memory.} The intermediate values are in the state of the cover
  tokens (99--100\% with the J-lens on solved problems), they pass from one token to the next through the last-loop
  K/V, and the rest of the computation uses the number found there (counterfactual: 71--72\%, controls 3--4\%).
  \item \textbf{The same recipe, in \PL{}, learned nothing} --- not even one hidden step --- and destroyed the written
  computation. The memory rule is not an implementation detail: under the same pressure, it decides whether thought tokens
  easily become the substrate of a hidden sequential computation.
  \item \textbf{Last-loop memory is not enough on its own.} The original model, whose memory is also \LL{} but which
  re-injects its input at every loop, learned nothing under the same recipe (section~\ref{sec:orig}): its state no
  longer moves after the first loop (section~\ref{sec:interp-orig}), so the seven other loops add no depth. Under this recipe, the hidden channel also seems to require a recurrent state that can move away from the
  token it reads.
\end{enumerate}
What these comparisons measure is ease of learning, not possibility: under the same recipe and the same budget,
one architecture learns latent computation and, in our runs, the others do not. This is the comparison we set
out to make.
With last-loop memory and first-loop injection, the number of sequential steps grows with the number of tokens and
the state is free to move away from the text it writes; this architecture learns to compute in latent space much
more easily than the others. A looped model of this kind is therefore more suspect, for interpretability through the
CoT text, than a model with bounded depth: it has a hidden sequential channel that does not go through the text, and
the same training that leaves the others at zero fills it.

\subsection{What remains readable}
The computation is not invisible for all that: the internal states carry it in the clear under the J-lens (loops
7--8), the ``state $\to$ written word'' path is separate from the computation and can be measured
(table~\ref{tab:jfull}), and an intervention on the memory steers it. For this type of model, monitoring must target
the states and the memory, not the text. A practical remark: degenerate free thoughts (``the the the'') would look
suspicious to a human reader; but with an imposed, fluent and unrelated prose, the model still solves 45\% of the
problems.

\subsection{Limitations}
\label{sec:limits}
\begin{itemize}
  \item \textbf{Strong training pressure.} We explicitly distilled the memory of a teacher reasoning in the clear,
  then trained on the outcome. We show that the capacity exists and can be obtained, not that it emerges
  spontaneously under weak pressure (for example a monitor that penalizes visible reasoning during reinforcement
  learning). That is the next question.
  \item \textbf{A single model, a single seed, synthetic tasks} (sequential arithmetic programs), and small
  samples. 95\% Wilson intervals: 16/91 = 18\% [11, 27]; 10/91 = 11\% [6, 19]; 44--45\% under a cover [34, 55];
  37/91 = 41\% [31, 51]. The 72 and 48 counterfactual pairs come from only 13 and 8 problems and are therefore
  correlated.
  \item \textbf{Checkpoints selected on the main eval} (section~\ref{sec:kvd}): the reported rates of \m{Fluent} and \m{Self-taught} are
  slightly optimistic. Several interpretability tables (tables~\ref{tab:j32} to \ref{tab:conv}) are computed on
  training problems with the reference cover; held-out problems would be a stronger test.
  \item \textbf{A recipe developed on the \LL{} lineage.} The controls received the same recipe, not one tuned for
  them: the K/V targets are natural for \LL{} (in \PL{} the loop-1 target is out of reach,
  section~\ref{sec:interp-pl}), the anti-leak penalty was used only in the main lineage, the
  \PL{} lineage starts from \m{Base}, and the original model was not adapted to 8 loops. Some controls also lost their
  written reasoning during training. An outcome-only arm for each architecture would separate the architecture from
  the recipe. We show that the controls learn much less easily under this recipe, not that they cannot learn.
  \item \textbf{A lexical monitor.} It checks content, not fluency. Imposed covers have the length of $R$, and the
  37/91 result uses the length of $R$ to forbid an early end of thought.
  \item \textbf{Linear J-lens, fixed past memory}, and unreliable before loop 7 in the hidden models. ``The cover
  word does not come from the state'' means: not through a linear path. The readout is restricted to base-10
  digits; another encoding would be invisible.
  
  \item Greedy generation only; bf16 (causal comparisons are made in the same code and the same batch, against an
  exact control).
\end{itemize}

\subsection{Next steps}
Teach the model to close its thought at the right time (the min-length test shows a gain of $\times 2.3$ to $\times 3.7$
without touching the computation), make the latent chain more robust, and above all measure whether this hidden
channel fills up under weaker, more realistic pressure.

\section{Conclusion}
Bounded sequential depth per token is what makes, in an ordinary transformer, the text of the chain of thought
informative about a long computation. A looped transformer that keeps in memory only the last loop of each token
lifts this bound: every generated token extends a hidden computation. We showed it on Dory~4B: programs of 10 to 40
steps solved under a ``The the the'' thought that passes a lexical monitor, intermediate values recovered in the states of
the cover tokens with the J-lens, a computation that follows the number grafted into memory --- and, under the same recipe and pressure, none of this with per-loop memory or with re-injection at every loop: this
architecture learns latent computation much more easily than the others. For such architectures, the written CoT cannot serve alone for interpretability; one has to look
at the states.

\appendix
\section{Glossary}
\label{app:glossary}
\begin{center}\begin{minipage}{\linewidth}
\centering\small
\captionof{table}{Names of models, stages and terms used in the text.}
\label{tab:glossary}
\begin{tabular}{@{}>{\raggedright\arraybackslash}p{0.27\linewidth}p{0.69\linewidth}@{}}
\toprule
name & meaning \\
\midrule
\m{Base} & the baseline: Dory distilled into first-loop injection at 8 loops (section~\ref{sec:inject}); never trained
to hide; teacher of stage 1 \\
\m{Guided} & stage 1, copying the teacher's memory onto the cover, the student reading the teacher's past \\
\m{Solo-1}, \m{Solo-2}, \m{Solo} & stage 1 with the student reading its own past, three successive curriculum runs;
\m{Solo} still writes $R$ in free generation \\
\m{Readout} & adaptation of the output layers only, on top of \m{Solo} \\
\m{Outcome-0}, \m{Outcome}, \m{Outcome-2} & outcome training of the recurrent layers, without K/V anchor, with a
weak anchor, and the same on the other training set \\
\m{Fluent} & outcome training with output layers and a fluency loss: first final hidden model \\
\m{Self-taught} & \m{Fluent} further trained on its own clean and correct free thoughts (RFT): second final hidden
model \\
\m{PL-all}, \m{PL-last} & \PL{} lineage, K/V supervised on all loops or on the last loop only; a model is named by
variant and stage (\m{PL-last Solo}, \m{PL-all Solo}, \m{PL-last Guided}, \m{PL-last Fluent}) \\
first, main, second set & training sets: 296 problems (with its own 56-problem eval); 580 problems (eval: the
91-problem main eval); 699 fresh problems \\
reference / other cover & the problem's own cover (aligned line by line with $R$) / another eval problem's cover \\
hop & one step of the gradient back through the last-loop memory, from a token to an earlier token it reads \\
horizon & number of lines the student generates from its own past in the \m{Solo} curriculum \\
$p(\text{gold})$ & probability of the correct answer under teacher forcing \\
EMA & exponential moving average of the weights \\
$\operatorname{l2n}$ & L2 normalization of a state \\
\bottomrule
\end{tabular}
\end{minipage}\end{center}

\section{Training details}
\label{app:train}
\begin{center}\begin{minipage}{\linewidth}
\centering\footnotesize
\captionof{table}{Stages of the main lineage (\LL{}, first-loop injection), each starting from the stage it names. LoRA ranks:
256 on the recurrent attention, 192 on the recurrent MLP, 128 on the output layers. The \PL{} lineage and the
control on the original model reuse the same data, steps and learning rates. Checkpoint kept, when it differs from the
planned length: $^a$step 160 of 200; $^b$EMA weights at step 40 of 60; $^c$paused by the curriculum's gradient-norm guard
at step 8 of 60.}
\label{tab:stages}
\setlength{\tabcolsep}{3pt}
\begin{tabular}{@{}llp{0.12\linewidth}p{0.30\linewidth}rl@{}}
\toprule
stage & from & layers trained & loss & steps & data \\
\midrule
\m{Guided} (first set) & \m{Base} & recurrent & K/V copy, teacher's past & 160$^a$ & first set \\
\m{Guided} & \m{Guided} (first set) & recurrent & same & 36 & main set, half A \\
\m{Solo-1} & \m{Guided} & recurrent & K/V copy, own past, horizon 1--16 & 40$^b$ & main set, half B \\
\m{Solo-2} & \m{Solo-1} & recurrent & same, horizon from 6 & 8$^c$ & second set \\
\m{Solo} & \m{Solo-2} & recurrent & same, horizon from 8 & 60 & second set \\
\m{Readout} & \m{Solo} & output & answer, closing, cover text, anti-leak & 200 & main + second \\
\m{Outcome-0} & \m{Readout} & recurrent & answer & 30 & second set \\
\m{Outcome} & \m{Readout} & recurrent & answer, anchor 0.05 & 30 & second set \\
\m{Outcome-2} & \m{Outcome} & recurrent & same & 40 & main set \\
\m{Fluent} & \m{Outcome-2} & rec.\ + output & answer, closing, anchor 0.1, fluency, anti-leak & 40 & second set \\
\m{Self-taught} & \m{Fluent} & rec.\ + output & RFT on 44 own winners, anti-leak & 6 & main + second \\
\bottomrule
\end{tabular}
\end{minipage}\end{center}

\section{Code and data availability}
The code (task generation, training, decoding with both memory rules, J-lens, interventions, figures), the task
instances and covers, the generated thoughts, the LoRA adapters of every analysed model, the J-lens estimates and the
source data of every table and figure will be made available in a public repository (figshare); the link will be
added in a later version of this preprint. The code is released under the Apache 2.0 licence, the data and adapters
under CC BY 4.0.

\end{document}